# Spatio-Temporal Long-range Attention Neural Network

Ling Wang[1,2,5], Li Wang[3], Tinghui Chen[4], Qin Xie[1], Jiufang Chen[1,2]

[1]School of Computer Science and Artificial Intelligence, Civil Aviation Flight University of China, Deyang, 618307, China
[2]Dazhou Key Laboratory of Government Data Security, Sichuan University of Arts and Science, Dazhou, 635000, China
[3]Beijing Dianke Zhixin Technology Co., Ltd., Beijing, 100192, China
[4]School of Software Engineering, Chengdu University of Information Technology, Chengdu, 610225, China
[5]School of Information Science and Engineering, Yanshan University, Qinhuangdao, 066004, China
wangling1820@gmail.com, wangli@sgchip.sgcc.com.cn, chenth@cuit.edu.cn, xieqin_6@163.com, chenjurl@outlook.com

***Abstract*—Spatio-temporal neural networks (ST-Nets) are adopted to learn spatial and temporal patterns from structured sequential data for downstream tasks, such as skeleton-based action recognition. Recent ST-Nets have obtained remarkable success based on graph convolutional networks and recurrent neural networks. However, existing methods may have limited capability in capturing complex long-range spatial and temporal correlations. For example, correlations between spatially distant joints and dependencies between temporally distant frames in skeleton sequences. To address this limitation, we propose a Spatio-Temporal Long-range Attention Neural Network (STL-AttNet) with two-fold ideas: a) a spatio-temporal long-range dependency modeling framework is proposed; b) a context-aware attention mechanism is developed to model the importance of different temporal patterns. Experimental results on two real skeleton action datasets demonstrate that the proposed STL-AttNet obtains a significant accuracy gain over several existing methods on the action recognition task.**

## I. Introduction

Spatio-temporal neural networks (ST-Nets) are widely adopted to jointly model spatial and temporal patterns in structured sequential data [1-23]. Skeleton-based action recognition is a representative application of ST-Nets, where actions are represented by sequences of body joints and their coordinates [24]. Compared with conventional RGB-based methods, skeleton data provide a compact representation and are less sensitive to appearance, background, and illumination variations [25]. Since skeleton sequences contain both spatial dependencies among joints and temporal dependencies across frames, ST-Nets have been widely adopted for skeleton-based action recognition. Existing methods mainly employ graph convolutional networks [1, 3, 26-36] and recurrent neural networks [37] to model spatial and temporal dependencies, respectively.

Graph convolutional networks (GCNs) [30, 38-42] are adopted to model the spatial structure of skeleton data by representing joints as nodes and their physical connections as edges. However, graph convolution performs local feature aggregation within a limited spatial neighborhood, making it difficult to capture long-range correlations among spatially distant joints. For example, actions involving hand-foot coordination may require modeling the relationship between joints that are not directly connected in the human body structure and are spatially distant from each other. Such long-range dependencies may exceed the effective receptive field of graph convolution and thus cannot be effectively captured.

Temporal relationships among skeleton frames are also important for action recognition. Recurrent neural networks (RNNs) have been widely used to model temporal dynamics by sequentially processing sequential data like skeleton data [43]. However, the output at the current time step mainly depends on the previous hidden state and the current input, making it difficult to directly capture dependencies between temporally distant frame. In some actions, the overall behavior is determined by a few non-consecutive movements. Sequential learning may overlook the relationships between these informative frames, resulting in insufficient modeling of long-range temporal dependencie.

To address these limitations, a Spatio-Temporal Long-range Attention Neural Network (STL-AttNet) is proposed to enhance long-range spatial and temporal dependency modeling. Specifically, a spatial self-attention module is first developed to capture long-range correlations among skeleton joints. Joint position, motion, and category information are mapped into a common feature space, and self-attention is employed to model pairwise relationships among joints, allowing spatially distant joints to directly interact. Second, a temporal self-attention module is designed to model dependencies among skeleton frames with different temporal distances while preserving temporal order. Finally, a context-aware attention module is introduced to learn global contextual information and dynamically estimate the importance of different frames. The temporal features are then weighted and aggregated to obtain a global temporal representation for action recognition.

The rest of this paper is structured as follows. Section II details the proposed STL-AttNet model. Experimental setups and results are presented and analyzed in Section III. Finally, Section IV concludes the paper with a summary of our contributions and future work.

# II. PROPOSED MODEL

This section presents the proposed Spatio-Temporal Long-range Attention Neural Network (STL-AttNet) in detail. The STL-AttNet consists of three main modules: the spatial self-attention module, the temporal self-attention module, and the context-aware attention module. For clarity, notations and problem formulation and the three modules are introduced separately below.

## *A. Notations and Problem Formulation*

In this study, bold lowercase letters like $\mathbf{x}$ and bold capital letters like $\mathbf{X}$ denote vectors and matrices, respectively. Squiggle letters like X denote sets, and non-bold letters like $x$ represent scalars. If not clarified specifically, all vectors are denoted in column form.

Let S = $\{F_1, F_2, F_3, \ldots, F_L\}$ be a skeleton sequence with $L$ frames whose indices are sorted by timestamp. The $l$-th frame $F_l \in \mathrm{S}$ consists of a set of joint information (i.e., 3D Cartesian coordinate position with joint type) $F_l = \{\mathbf{p}_l^1, \ldots, \mathbf{p}_l^K\}$, where $K$ is the number of joint types. For the $k$-th joint in each frame, we represent its type by a one-hot vector $\boldsymbol{t}_k \in \mathbb{R}^K$, where only the unit at the k-th position is 1, and all others are 0. Then, given a skeleton sequence S, our task is to recognize the action from S.

## *B. Spatio Self-Attention Module*

In this study, a spatial self-attention module is designed to capture spatio long-range dependencies among skeleton joints. The module exploits the ability of self-attention to lean long-range relationships between joints and obtains the spatio structural features in each skeleton frame.

For the $l$-th joint in the $k$-th skeleton frame, its position, motion, and category information are embedded into the same $d$-dimensional embedding space via corresponding embedding layers. For example, the embedding representation of the joint position is defined as shown as

$$\mathbf{p}_l^k = \phi\left(\mathbf{W}_2 \phi\left(\mathbf{W}_1 \mathbf{p}_l^k + \mathbf{b}_1\right) + \mathbf{b}_2\right) \tag{1}$$

where $\tilde{\mathbf{p}}_l^k$ denotes the embedded joint position, $\mathbf{W}_1$ and $\mathbf{W}_2$ denote the weight matrices of the position embedding layers, $\mathbf{b}_1$ and $\mathbf{b}_2$ denote their bias vectors. and $\phi$ denotes the activation function. Similarly, the joint motion information is embedded using an embedding layer and defined as

$$\mathbf{v}_l^k = \phi\left(\mathbf{W}_4 \phi\left(\mathbf{W}_3 \mathbf{v}_l^k + \mathbf{b}_3\right) + \mathbf{b}_4\right) \tag{2}$$

where $\tilde{\mathbf{v}}_l^k$ denotes the embedded motion vector of a skeleton joint, while $\mathbf{W}_3$ and $\mathbf{W}_4$ denote the weight matrices of the motion embedding layers, and $\mathbf{b}_3$ and $\mathbf{b}_4$ denote their bias vectors. The category information of each skeleton joint is then embedded as

$$\tilde{\mathbf{t}}_k = \phi\left(\mathbf{W}_6 \phi\left(\mathbf{W}_5 \mathbf{t}_k + \mathbf{b}_5\right) + \mathbf{b}_6\right) \tag{3}$$

where $\tilde{\mathbf{t}}_k$ denotes the embedded joint-category representation; $\mathbf{W}_5$ and $\mathbf{W}_6$ denote the weight matrices of the category embedding layers, and $\mathbf{b}_5$ and $\mathbf{b}_6$ denote their bias vectors.

To construct the representation of the $j$-th joint, the three types of information are fused. Specifically, the position and motion representations are first added to obtain a dynamic feature representation, which is then combined with the joint-category representation. This design allows self-attention to disregard the physical distance between joints while retaining their distinctive category information. The fusion process is defined as

$$\mathbf{n}_l^k = \mathbf{p}_l^k + \mathbf{v}_l^k + \tilde{\mathbf{t}}_k \tag{4}$$

where $\mathbf{n}_l^k$ denotes the feature vector of the $l$-th joint in the $k$-th skeleton frame. Accordingly, the feature vectors of all joints in the i-th frame can be obtained and denoted by $\mathbf{N}_l$.

Skeleton actions are represented via the relationships among joints within each skeleton frame. However, modeling and capturing long-range relationships among joints is challenging. Inspired by the self-attention in machine translation to learn relationships between words while being less sensitive to their sequential distance, self-attention is employed to learn long-range correlations between every pair of joints within each skeleton frame. To allow the module to simultaneously capture long-range correlations from different feature subspaces, multi-head attention (MH) is adopted as

$$\mathbf{M}_l = \mathrm{MH}\left(\mathbf{N}_l\right) = \left[\mathbf{D}_1; \mathbf{D}_2; \ldots; \mathbf{D}_I\right] \mathbf{W}^O \tag{5}$$

where $\mathbf{M}_l$ denotes the joint feature matrix in different feature subspaces, $I$ denotes the total number of attention heads, and $\mathbf{W}^O$ denotes the parameter matrix adopted for feature fusion. For the $i$-th head, the $\mathbf{D}_i$ is computed as

$$\mathbf{D}_i = \mathrm{SDPA}\left(\mathbf{N}_l \mathbf{W}_i^Q, \mathbf{N}_l \mathbf{W}_i^K, \mathbf{N}_l \mathbf{W}_i^V\right) \tag{6}$$

where $\mathbf{W}_i^Q$, $\mathbf{W}_i^K$, and $\mathbf{W}_i^V$ project the input joint spatial features into the $i$-th feature subspace. SDPA denotes scaled dot-product attention, which calculates the correlation between each joint and all other joints regardless of their physical distance, thereby capturing long-range joint correlations. The operation is defined as

$$\mathrm{SDPA}\left(\mathbf{Q}, \mathbf{K}, \mathbf{V}\right) = \mathrm{softmax}\left(\frac{\mathbf{Q}\mathbf{K}^\top}{\sqrt{d}}\right) \mathbf{V} \tag{7}$$

where $\mathbf{Q}$, $\mathbf{K}$, and $\mathbf{V}$ denote the Query, Key, and Value matrices, respectively, and $d$ denotes the feature dimension used as the scaling factor. To enhance the representation capability of the self-attention network and prevent the loss of skeleton-joint information, a residual connection, layer normalization, and two fully connected layers are introduced, as defined by

$$\begin{cases} \mathbf{M}_l = \text{LayerNorm}\left(\mathbf{M}_l + \mathbf{N}_l\right) \\ \mathbf{O}_l = \phi\left(\mathbf{W}_8\left(\phi\left(\mathbf{W}_7\mathbf{M}_l + \mathbf{b}_7\right)\right) + \mathbf{b}_8\right) \end{cases} \tag{8}$$

where $\tilde{\mathbf{M}}_l$ denotes the input feature matrix of the layer normalization and residual connection. $\mathbf{O}_l$ denotes the output feature of the two fully connected layers. $\mathbf{W}_7$ and $\mathbf{W}_8$ denote the weight matrices of the motion embedding layers, and $\mathbf{b}_7$ and $\mathbf{b}_8$ denote their bias vectors. For simplicity, the computation of the above spatial self-attention block (SSAB) is abbreviated as

$$\mathbf{O}_l = \text{SSAB}\left(\mathbf{N}_l\right) \tag{9}$$

After the first self-attention block, the resulting representation has aggregated structural feature embeddings from all skeleton joints. To capture more complex feature transformations via self-attention, stacked self-attention blocks are employed. The $q$-th block ($q > 1$) takes the output of the preceding block as input and is defined as

$$\mathbf{O}_l^q = \text{SSAB}\left(\mathbf{O}_l^{q-1}\right) \tag{10}$$

where $\mathbf{O}_l^q$ denotes the feature matrix containing the structural feature vectors of all skeleton joints produced by the spatial self-attention module.

## *C. Temporal Self-Attention Module*

A temporal self-attention module is designed to learn long-range correlations among skeleton frames and obtain temporal features across the sequence. By injecting temporal information into the joints of each skeleton frame, the module preserves temporal order while reducing the dependence on the distance between frames. Specifically, a temporal positional vector is first introduced. For the $l$-th joint in the $k$-th skeleton frame, its temporal information is embedded via an embedding layer as

$$\tilde{\mathbf{z}}_l^k = \phi\left(\mathbf{W}_{10}\phi\left(\mathbf{W}_9\mathbf{z}_l^k + \mathbf{b}_9\right) + \mathbf{b}_{10}\right) \tag{11}$$

where $\tilde{\mathbf{z}}_l^k$ denotes the embedded temporal feature vector of the $j$-th joint in the $i$-th skeleton frame, $\mathbf{W}_{10}$ and $\mathbf{W}_9$ denote the embedding-layer parameter matrices, and $\mathbf{b}_{10}$ and $\mathbf{b}_9$ denote the corresponding bias vectors. The temporal feature vectors of all joints in the $l$-th frame form the temporal feature matrix $\tilde{\mathbf{Z}}_l$. The spatial structural features of the joints are then fused with their temporal feature vectors as

$$\mathbf{F}_l = \mathbf{O}_l^q + \mathbf{Z}_l \tag{12}$$

where $\tilde{\mathbf{F}}_l$ denotes the feature matrix obtained by fusing the structural and temporal features of all joints in the $l$-th skeleton frame. To obtain a frame-level spatial representation, global average pooling (GAP) is applied to aggregate the structural features of all joints in each skeleton frame, producing the frame-level spatial feature vector $\mathbf{f}_l$. The operation is defined as

$$\mathbf{f}_l = \text{GAP}\left(\mathbf{F}_l\right) \tag{13}$$

where GAP denotes the global average pooling operation. After this operations, the spatial features of all skeleton frames in the sequence can be obtained and denoted by $\mathbf{F}$.

A sequence of temporally ordered skeleton frames describes the action performed over time, and the correlations between frames may vary with their temporal distance. Hence, it is necessary to model and capture long-range temporal correlations among frames. In this case, a temporal self-attention network is employed to learn the long-range temporal correlations between different frames, thereby obtaining temporal features for each skeleton frame. Given a skeleton action sequence, temporal self-attention models the correlation between every pair of frames and produces a temporal representation for each frame. Since the self-attention operation in the temporal module differs from that in the spatial module mainly in the input representation, its detailed mechanism is omitted for brevity. The computation of the temporal self-attention block (TSAB) is given as

$$\mathbf{H} = \text{TSAB}\left(\mathbf{F}\right) \tag{14}$$

After the first temporal self-attention block, the resulting representation aggregates temporal information across the skeleton sequence. To capture more complex temporal transformations, stacked temporal self-attention blocks are employed. The $p$-th block ($p > 1$) is defined as

$$\mathbf{H}^p = \text{TSAB}\left(\mathbf{H}^{p-1}\right) \tag{15}$$

where $\mathbf{H}^p$ denotes the output of the stacked temporal self-attention modules, which contains the temporal feature vector of each skeleton frame.

## *D. Context-Aware Attention Module*

To assign different levels of attention to different temporal patterns in the skeleton sequence, a context-aware attention module based on a long short-term memory (LSTM) network is designed. The input is the sequence of spatial feature vectors ordered according to their timestamps, denoted by $\mathbf{f}_l^o$, and its computation is given as

$$\mathbf{f}_l^o = \mathrm{GAP}\left(\mathbf{O}_l^q\right) \tag{16}$$

The hidden state of the LSTM corresponding to the $l$-th skeleton spatial feature vector is denoted by $\mathbf{h}_l$ and is computed as

$$\mathbf{h}_l = \mathbf{o}_l \odot \tanh\left(\mathbf{c}_l\right) \tag{17}$$

where $\mathbf{o}_l$ denotes the output gate, and $\mathbf{c}_l$ denotes the recurrent cell state when the $l$-th skeleton spatial feature is input. The output gate is computed as

$$\mathbf{o}_l = \sigma\left(\mathbf{W}_{io}\mathbf{f}_l^o + \mathbf{b}_{io} + \mathbf{W}_{ho}\mathbf{h}_{l-1} + \mathbf{b}_{ho}\right) \tag{18}$$

where $\mathbf{W}_{io}$ and $\mathbf{W}_{ho}$ denote the parameter matrices of the output gate, $\mathbf{b}_{ho}$ denotes its bias vector, $\mathbf{h}_{l-1}$ denotes the hidden state at the previous time step, and $\sigma$ denotes the sigmoid function. The recurrent state $\mathbf{c}_l$ at the $l$-th time step is computed as

$$\mathbf{c}_l = \mathbf{e}_l \odot \mathbf{c}_{l-1} + \mathbf{i}_l \odot \mathbf{g}_l \tag{19}$$

where $\mathbf{e}_l$, $\mathbf{i}_l$, and $\mathbf{g}_l$ denote the forget gate, input gate, and candidate state, respectively. The forget gate is computed as

$$\mathbf{e}_l = \sigma\left(\mathbf{W}_{ie}\mathbf{f}_l^o + \mathbf{b}_{ie} + \mathbf{W}_{he}\mathbf{h}_{l-1} + \mathbf{b}_{he}\right) \tag{20}$$

where $\mathbf{W}_{ie}$ and $\mathbf{W}_{he}$ denote the parameter matrices of the forget gate, and $\mathbf{b}_{he}$ denotes its bias vector. The input gate is computed as

$$\mathbf{i}_l = \sigma\left(\mathbf{W}_{ii}\mathbf{f}_l^o + \mathbf{b}_{ii} + \mathbf{W}_{hi}\mathbf{h}_{l-1} + \mathbf{b}_{hi}\right) \tag{21}$$

where $\mathbf{W}_{ii}$ and $\mathbf{W}_{hi}$ denote the parameter matrices of the input gate, and $\mathbf{b}_{hi}$ denotes its bias vector. The candidate state is computed as

$$\mathbf{g}_l = \tanh\left(\mathbf{W}_{ig}\mathbf{f}_l^o + \mathbf{b}_{ig} + \mathbf{W}_{hg}\mathbf{h}_{l-1} + \mathbf{b}_{hg}\right) \tag{22}$$

where $\mathbf{W}_{ig}$ and $\mathbf{W}_{hg}$ denote the parameter matrices of the candidate-state transformation, and $\mathbf{b}_{hg}$ denotes its bias vector. The hidden state at the last time step is adopted as the global contextual feature vector of the action by

$$\mathbf{g}_c = \mathbf{h}_L \tag{23}$$

To model frame-level attention, a frame-level attention layer is introduced to dynamically calculate the attention weight of each skeleton frame and aggregate the temporal features of all frames into a global temporal feature representation as

$$\mathbf{g}_t = \sum\nolimits_{l'=1}^{L} \alpha_{l'} \mathbf{h}_{l'}^t \tag{24}$$

where $\alpha_l$ denotes the attention weight associated with the $l$-th skeleton frame, determining whether the frame should be emphasized or suppressed for action recognition. The attention layer learns the importance of each frame by jointly considering the global contextual representation and the temporal feature of that frame by

$$\tilde{\alpha}_l = \mathbf{g}_c \mathbf{W}_5 \times \mathbf{W}_6 \mathbf{h}_l^t \tag{25}$$

where $\tilde{\alpha}_l$ denotes the attention score corresponding to the temporal feature of the $l$-th frame. $\mathbf{W}_5$ and $\mathbf{W}_6$ denote the parameter matrices of the attention layer. Then, the attention scores are normalized to obtain the attention weights by

$$\alpha_l = \frac{\exp\left(\tilde{\alpha}_l\right)}{\sum\nolimits_{l'}^{L} \exp\left(\tilde{\alpha}_{l'}\right)} \tag{26}$$

To fuse the temporal feature representation and the contextual vector, a gated fusion neural network layer is designed. The gate vector is computed by

$$\mathbf{x} = \sigma\left(\mathbf{W}_x\left[\mathbf{g}_t ; \mathbf{g}_c\right] + \mathbf{b}_x\right) \tag{27}$$

where $\mathbf{W}_x$ denotes the parameter matrix of the gated fusion layer, and $\mathbf{b}_x$ denotes its bias vector. $[\cdot\,;\,\cdot]$ denotes feature vector concatenation. The temporal and contextual features are fused according to

$$\mathbf{g} = \left(1 - \mathbf{x}\right) \odot \mathbf{g}_t + \mathbf{x} \odot \mathbf{g}_c \tag{28}$$

where $\mathbf{g}$ denotes the final behavior representation after fusion. Finally, the softmax function is employed to calculate the behavior classification probability $\hat{\mathbf{y}}$ by

$$\hat{\mathbf{y}} = \mathrm{softmax}\left(\mathbf{g}\right) \tag{29}$$

In detail, each element of $\hat{y}^c$ in $\hat{\mathbf{y}}$ represents the predicted probability that the input action sequence belongs to the corresponding action class.

## *E. Model Optimization*

In this study, to align the model’s predicted probability distribution of action categories more closely with the ground-truth categories of the skeleton data, a cross-entropy loss function is employed to optimize the classification model’s performance. However, due to constraints such as limited computational power and memory in the experimental environment, combined with the rapid growth in the number of model parameters, it is not feasible to perform parallel computation using the entire dataset at once [29, 44-70]. Consequently, a mini-batch training approach is adopted, where the model is trained on small subsets of the data in each iteration; the specific calculation process for the cross-entropy loss function is shown as

$$J = -\frac{1}{\left|\mathcal{D}\right|} \sum_{d \in \mathcal{D}} \sum_{c=1}^{C} y_d^c \log\left(y_d^c\right) + \left(1 - y_d^c\right) \log\left(1 - y_d^c\right) \tag{30}$$

where $J$ represents the cross-entropy loss value; denotes the mini-batch training set; $d$ represents a training sample within that set. $y_d^c$ stands for the ground-truth action category label corresponding to sample D, and $\hat{y}_d^c$ in $\hat{\mathbf{y}}$ represents the model’s predicted probability for the sample’s action category. The calculation process reveals that the cross-entropy loss function quantifies the discrepancy between the predicted probabilities and the ground-truth values; thus, a lower cross-entropy loss value indicates higher recognition accuracy and superior model performance.

# III. EXPERIMENT AND RESULTS

In this section, we introduce two skeleton action datasets used to evaluate the effectiveness of the proposed STL-AttNet and benchmark its performance against several existing baselines.

## *A. Experiment Settings*

***Datasets.***

**NTU RGB+D 60** [71]**:** The NTU RGB+D 60 dataset is a publicly available human action dataset released by Nanyang Technological University (NTU), Singapore. In this study, the skeleton data provided by the dataset are used for experimental evaluation. The skeleton dataset contains 60 action categories performed by 40 different human subjects. Each action is simultaneously captured from different viewpoints using three Kinect v2 cameras, resulting in a total of 56,880 samples. Each sample contains 25 human skeleton joints, and the three-dimensional spatial coordinates of each joint are recorded at every time step. Following the evaluation protocols specified in the dataset guidelines, two evaluation protocols, namely Cross-Subject (CS) and Cross-View (CV), are adopted to assess model performance.

**UTD-MHAD** [72]: The UTD-MHAD dataset is a publicly available human action dataset released by the University of Texas at Dallas (UTD). In this study, the skeleton data provided by the dataset are used for experimental evaluation. The skeleton dataset contains 27 action categories, with each action performed by eight different subjects, resulting in 861 complete samples. Each sample contains 20 human skeleton joints, and the three-dimensional spatial coordinates of each joint are recorded at every time step. Following the Cross-Subject evaluation protocol specified by the dataset guidelines, samples performed by subjects with odd-numbered IDs are used as the training set, while samples performed by subjects with even-numbered IDs are used as the testing set. The recognition accuracy on the testing set is then used to evaluate the action recognition performance of the models.

***Evaluation Protocols.***

In the experiments, recognition accuracy, which is widely used in skeleton-based action recognition, is adopted as the evaluation metric. Recognition accuracy is defined as the percentage of correctly classified test samples among all test samples. The metric is given as

$$Accuracy = \frac{1}{\left|\mathcal{S}_{test}\right|} \sum_{s \in \mathcal{S}_{test}} \delta\left(model\left(s\right) = \mathbf{y}\right) \tag{31}$$

where $\mathrm{S}_{test}$ denotes the test dataset, and *model* denotes the model being evaluated, whose input is a sample from the test dataset. $\delta$ denotes an indicator function that returns 1 when the specified condition is true, and 0 otherwise. $\mathbf{y}$ denotes the one-hot encoded vector of the ground-truth action category.

***Compared Models.***

To evaluate the effectiveness of the proposed method, the STL-AttNet is compared with ten existing methods, including approaches based on handcrafted features, convolutional neural networks, recurrent neural networks, graph convolutional neural networks, and self-attention mechanisms, i.e., JDM [73], ST-GCN [74], MANs [75], SR-TSL [76], SOS [77], HDM [78], DCM+SAM [79], HAMLET [80], CA-GCN [81], TS-SAN [82].

***Training Settings.***

a) The experiments were conducted on a computer equipped with an Intel Core i7-7500U CPU, 32 GB of available memory, an NVIDIA GeForce RTX 2080 Ti GPU, and a 256 GB solid-state drive.;

b) The operating system is Ubuntu 18.10. Visual Studio Code is used as the integrated development environment. The experiments were implemented in Python 3.8 using the PyTorch 1.8 deep learning framework.

c) In the training stage, Adam is first employed to pre-train the model to accelerate its convergence. The initial learning rate is set to 0.001, and the learning rate is decayed by a factor of 10 every 30 training epochs. After the 90th epoch, the training strategy is changed, and SGD is employed to fine-tune the model parameters with a learning rate of 0.0001. During this stage, the learning rate is decayed by a factor of 10 every 15 epochs, and the training process is completed at the 150- th epoch.

## *B. Comparison with State-of-the-Art Models*

Table I present the performance comparison between the proposed STL-AttNet and existing methods on the NTU60 and UTD-MHAD datasets, respectively. The following conclusions can be drawn from the experimental results.

a) **Comparison with self-attention-based methods.** Compared with DCM+SAN and TS-SAN, which employ self-attention mechanisms to model spatial or temporal information, respectively, STL-AttNet jointly models long-range spatial-temporal dependencies. As shown in Table I, STL-AttNet obtains recognition accuracies of 89.61% and 94.73% under the two evaluation protocols on NTU60, respectively, demonstrating the effectiveness of jointly modeling spatial and temporal dependencies.

b) **Comparison with context-aware methods.** Compared with CA-GCN, which enhances information exchange between skeleton joints using contextual information, STL-AttNet captures long-range dependencies through spatial-temporal attention and obtains higher recognition performance.

c) **Comparison with RNN-based methods.** Compared with MANs, which incorporates different RNN structures and attention mechanisms, STL-AttNet obtains better performance by explicitly modeling long-range dependencies between skeleton joints.

d) **Comparison with handcrafted-feature-based methods.** As shown in Table II, STL-AttNet obtains an accuracy of 96.81% on UTD-MHAD, outperforming JDM, SOS, HDM, DCM+SAM, and HAMLET. Without relying on handcrafted features, STL-AttNet effectively captures long-range spatial-temporal dependencies through attention mechanisms.

Overall, the experimental results on the two datasets demonstrate the effectiveness of STL-AttNet for skeleton-based action recognition.

## C. Analysis of the Effect of Embedding Dimension

In deep learning-based models, the embedding dimension provides a representation of the input information [83-106], and the model performance is affected by the embedding dimension. To investigate the effect of the embedding feature dimension on the performance of STL-AttNet and determine an appropriate setting, experiments are conducted on the NTU60 and UTD-MHAD datasets. The action recognition performance of STL-AttNet under different embedding dimensions is evaluated, and the results are shown in Fig. 1. The following observations and conclusions can be drawn:

a) The recognition accuracy of STL-AttNet on both datasets first increases and then decreases as the embedding feature dimension increases. A larger dimension improves the model’s representation capability when the dimension is small, while an excessively large dimension introduces

TABLE I. Comparison results on NTU60.

| Model | NTU60-CS | NTU60-CV |
| --- | --- | --- |
| **JDM** | 76.20 | 82.30 |
| **ST-GCN** | 81.50 | 88.30 |
| **MANs** | 82.67 | 93.22 |
| **DCM+SAN** | 86.18 | 92.21 |
| **SR-TSL** | 84.80 | 94.20 |
| **CA-GCN** | 86.80 | 94.10 |
| **TS-SAN** | 87.20 | 92.40 |
| **STL-AttNet** | **89.61** | **94.73** |

TABLE II. Comparison results on UTD-MHAD.

| Model | JDM | SOS | HDM | DCM+SAN | HAMLET | STL-AttNet |
| --- | --- | --- | --- | --- | --- | --- |
| **Accuracy** | 88.10 | 86.97 | 92.80 | 94.37 | 95.12 | **96.81** |

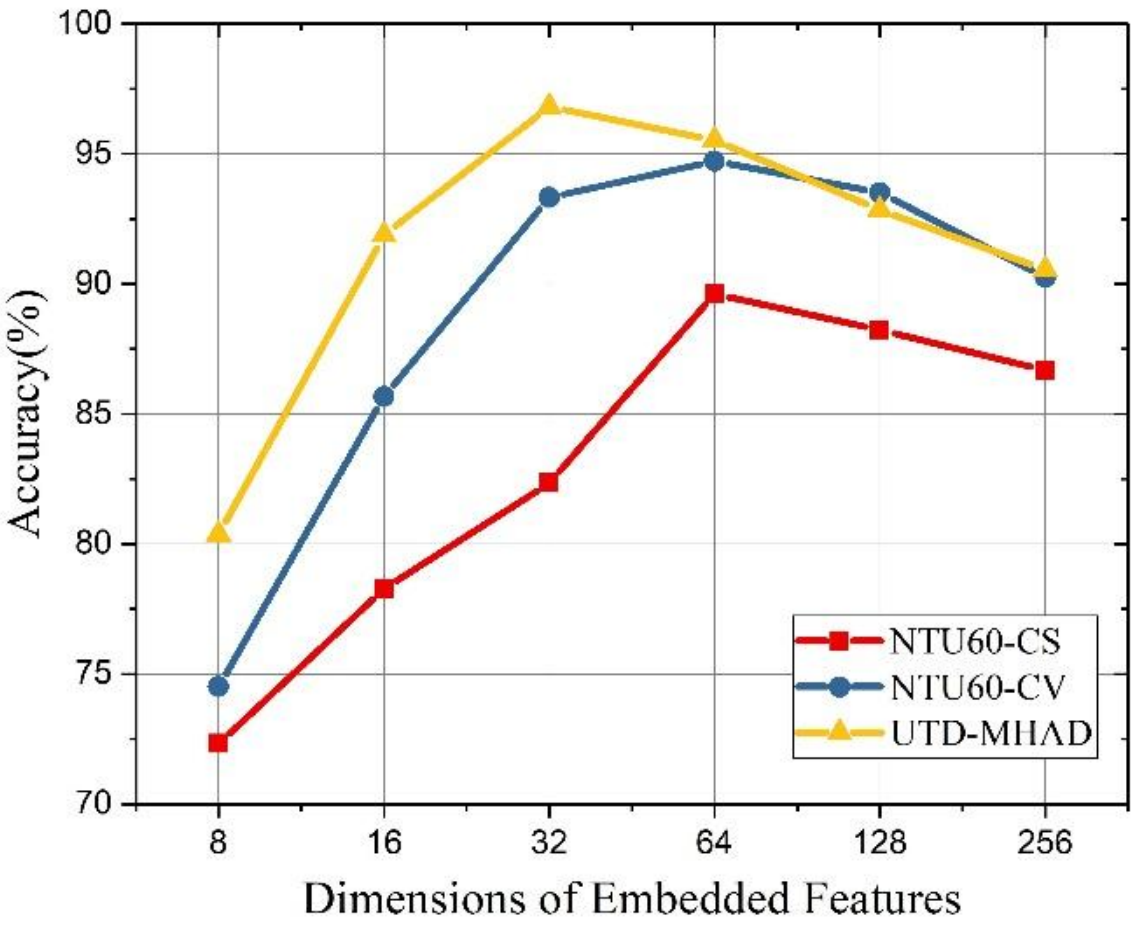

Fig. 1. Effect of embedding dimension on model performance.

more parameters and increases the risk of overfitting.

b) STL-AttNet obtains the best performance with a dimension of 64 on NTU60 and 32 on UTD-MHAD. This is because NTU60 contains more samples and action categories, requiring a larger feature dimension to provide sufficient representation capacity. Therefore, the embedding dimensions are set to 64 and 32 for NTU60 and UTD-MHAD, respectively.

c) The results show that STL-AttNet can obtain effective action recognition performance on datasets with different scales by adjusting the embedding dimension, demonstrating its adaptability to different datasets.

# IV. Conclusion

In this paper, a Spatio-Temporal Long-range Attention Neural Network (STL-AttNet) is proposed for skeleton-based action recognition. This model is designed to capture long-range spatial correlations among joints and temporal dependencies among frames. In addition, a context-aware attention mechanism is introduced to adaptively identify important temporal patterns. Experimental results on two real skeleton action recognition datasets demonstrate the effectiveness of STL-AttNet and its superior performance over several existing methods.